\documentclass[journal]{IEEEtran}

\ifCLASSINFOpdf
\else
   \usepackage{graphicx}
\fi
\usepackage{url}

\usepackage{graphicx}
\usepackage{cite}
\usepackage{amsmath,amssymb,amsfonts}
\usepackage{booktabs}
\usepackage{tabularx}
\usepackage{dcolumn}
\usepackage{url}
\usepackage{microtype}

\newcolumntype{L}{>{\raggedright\arraybackslash}X}
\newcolumntype{d}[1]{D{.}{.}{#1}}
\makeatletter
\newcolumntype{B}[1]{>{\boldmath\DC@{.}{.}{#1}}c<{\DC@end}}
\makeatother
\newcommand{\bnum}[2]{\multicolumn{1}{B{#1}}{#2}}
\newcommand{\bnuml}[2]{\multicolumn{1}{B{#1}@{}}{#2}}
\newcommand{\msd}[2]{$#1\,{\scriptstyle\pm\,#2}$}
\newcommand{\bmsd}[2]{$\mathbf{#1}\,{\scriptstyle\pm\,\mathbf{#2}}$}

\usepackage{xcolor}
\newif\ifshowchanges
\showchangesfalse

\definecolor{revcolor}{HTML}{1E8449}

\ifshowchanges
  \newcommand{\rev}[1]{\textcolor{revcolor}{#1}}
\else
  \newcommand{\rev}[1]{#1}
\fi

\begin{document}

\title{\rev{Do} Better Syllable Boundaries Improve\\
\rev{Pure} Spoken Language Models\rev{?}}

\author{Nicol~Visser and Herman~Kamper

\thanks{N.~Visser and H.~Kamper are with the Department of Electrical and Electronic Engineering, Stellenbosch University, South Africa (e-mail: 16986431@sun.ac.za; kamperh@sun.ac.za).}
\thanks{This work has been submitted to the IEEE for possible publication. Copyright may be transferred without notice, after which this version may no longer be accessible.}}

\markboth{Submitted to IEEE Signal Processing Letters}
{Visser and Kamper: Do Better Syllable Boundaries Improve Pure Spoken LMs?}
\maketitle

\begin{abstract}
Pure spoken language models are trained on discrete units from self-supervised speech encoders without text.
Syllable-scale units have recently reduced sequence lengths and \rev{bitrates of spoken language models, while} showing strong syntactic modeling performance.
\rev{However,} current unsupervised syllable boundaries still fall short of oracle \rev{alignments.}
\rev{We examine whether pursuing better boundary detection is worthwhile.}
We compare \rev{different} strategies in a controlled \rev{pipeline:}
fixed-rate \rev{pooling,}
\rev{the} unsupervised ZeroSyl method,
a lightweight supervised predictor,
and oracle forced alignments.
Every system mean-pools the same \rev{self-supervised features} within its segments, quantizes them, and trains a language model.
\rev{Supervised} and oracle boundaries follow true syllables more closely on clustering metrics.
\rev{Downstream, however,} unsupervised boundaries remain competitive, even leading \rev{on} lexical probing tasks,
\rev{with only modest oracle} gains on syntax and \rev{narrative.}
Boundary quality is therefore not the bottleneck \rev{for frozen-encoder spoken language models}.
\rev{However, boundaries still matter at low bitrate:} at roughly \rev{50~bit/s}, fixed-rate pooling \rev{trails on every probe.}
\rev{Higher-rate fixed pooling is competitive on lexical and narrative probes, though it still lags on syntax.}
\end{abstract}


\IEEEpeerreviewmaketitle

\begin{figure*}[t]
\centering
\includegraphics[width=\textwidth]{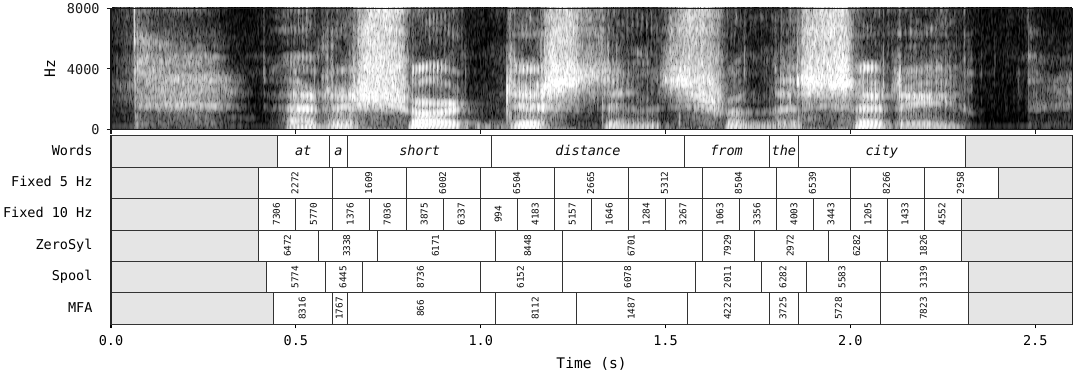}
\caption{Unit sequences under the five boundary strategies ($K{=}10\,000$) for the phrase \emph{at a short distance from the city}. Fixed 5 and 10~Hz place cuts on a regular grid; ZeroSyl, Spool, and MFA yield variable-length segments that follow the speech. Numbers are codebook IDs. Shaded regions are silence.}
\label{fig:systems-units}
\end{figure*}

\section{Introduction}

\IEEEPARstart{S}{poken} language models learn language directly from audio by training on discovered discrete units instead of text~\cite{lakhotia2021gslm}.
If successful, these models would enable speech systems without requiring parallel speech--text \rev{data} for system development.
This is a step toward the ``textless AI applications'' envisioned by the Zero Resource Speech Challenge~\cite{dunbar21zerospeech}.
The input units for these models usually come from clustering framewise features of a self-supervised encoder such as HuBERT~\cite{hsu2021hubert} or WavLM~\cite{chen2022wavlm}.
Because these units arrive at a much higher rate than text tokens, the resulting sequences are long and expensive to model~\cite{borsos2023audiolm,visser25dpslm}.
Syllable-scale tokenizers such as Sylber~\cite{cho2025sylber} and SyllableLM~\cite{baade2025syllablelm} address this by pooling features over syllable-like segments, reducing sequence length and bitrate.
In recent work\rev{,} we showed that this can be done \rev{with a simple procedure:} ZeroSyl~\cite{visser2026zerosyl} finds syllable boundaries through peak detection on the feature norms of a frozen WavLM, mean-pools features within the boundaries, and clusters the result.
This approach matches or \rev{outperforms} the more intricate syllabic tokenizers on downstream spoken language modeling probes.

\rev{However,} ZeroSyl's boundaries reach a boundary F1 of only 74\% when compared to forced-aligned syllables.
An obvious research direction is to close this gap.
\rev{This paper examines whether that improvement is worthwhile.}
\rev{Concretely, we test whether swapping unsupervised boundaries for supervised or even oracle syllable boundaries improves the downstream spoken language model.}
\rev{We also consider the opposite case: whether, if boundary quality does not matter much, boundary detection can be dropped entirely in favor of fixed-rate pooling.}

\rev{We answer both of these questions} with a controlled comparison.
One pipeline is used throughout: we mean-pool frozen WavLM features within identified boundaries, quantize with spherical $K$-means, collapse silences, and train a language model.
Only the boundary locations change.
We compare fixed-rate boundaries (5 and \rev{10~Hz}),
unsupervised ZeroSyl boundaries, a lightweight supervised boundary predictor trained on forced-aligned syllables (Spool),
and oracle syllable intervals from the Montreal Forced Aligner (MFA)~\cite{mcauliffe2017mfa}.
Our Spool predictor uses a non-standard phasor target with a lightweight architecture, and is therefore itself a secondary contribution of this paper.

On boundary and clustering \rev{metrics,} the ranking is exactly what supervision predicts: MFA $\approx$ Spool $>$ ZeroSyl.
\rev{However, this ranking does not hold for downstream spoken language modeling:}
ZeroSyl remains competitive with supervised and oracle boundaries, and even leads on lexical probes.
Better boundaries are therefore not the current bottleneck for spoken language modeling.
\rev{Nevertheless, boundaries cannot simply be discarded in favor of fixed-interval pooling:}
at a matched bitrate of roughly \rev{50~bit/s},
fixed-rate pooling is \rev{modestly} worse on every probe, \rev{while outperforming} ZeroSyl on \rev{lexical and narrative probes} only at a much higher bitrate.
Variable-rate segmentation therefore still matters, and unsupervised boundaries like those from ZeroSyl are sufficient \rev{for longer-range language modeling tasks}.
\rev{All models are available at: \url{https://github.com/nicolvisser/spool}.}

\section{Method}

We follow the ZeroSyl pipeline~\cite{visser2026zerosyl}, which \rev{extracts} framewise features from a frozen WavLM Large model~\cite{chen2022wavlm}, \rev{segments them, applies} mean-pooling and quantization, and finally \rev{trains} a causal language model \rev{on the resulting tokens.}
These components are identical across systems -- they differ only in where the segment boundaries fall.
We provide details for each component below.

\subsection{Features and pooling}

We encode \rev{16~kHz} audio with WavLM Large and take hidden states (\rev{50~Hz} frames of dimension 1024) from layer 22, the layer whose clusters agree best with syllable labels~\cite{visser2026zerosyl}.
Given boundaries, each segment is represented by the mean of the layer-22 frames it spans.
Any downstream difference between systems can therefore only come from the boundaries \rev{and how they interact with these frozen layer-22 features}.

\subsection{Boundary strategies}

\rev{The} \textbf{Fixed} \rev{strategy} places a boundary every 5 or 10 frames, giving constant \rev{10~Hz} and \rev{5~Hz} token rates.
The \rev{5~Hz} stride roughly matches the \rev{syllable-scale average token rate}, while \rev{the 10~Hz stride} halves the pooling span at double the rate.

\rev{The} \textbf{ZeroSyl} \rev{strategy} applies prominence-based peak detection to the smoothed L2 norm of frozen WavLM layer-13 features.
A~peak is a boundary if its prominence exceeds \rev{$0.45$ standard deviations} of the norm signal~\cite{visser2026zerosyl}.
It requires no labels and no training, and was inspired by the unsupervised word segmentation approach of Pasad et al.~\cite{pasad2024words}.

\rev{The} \textbf{MFA} \rev{strategy} uses oracle syllable intervals, obtained from forced IPA phone alignments~\cite{mcauliffe2017mfa} grouped into syllables with a rule-based syllabifier~\cite{gorman2013syllabify}.
\rev{On LibriSpeech, we align the published clean transcripts; these}
are the same alignments we evaluate against, so this system's boundaries are perfect by construction.
\rev{On Libri-Light, the book-derived transcripts are unnormalized and would align poorly.}
\rev{We therefore re-transcribe Libri-Light with NVIDIA NeMo Parakeet CTC 1.1B, select speaker-level US/UK MFA dictionaries (with G2P for OOV words), and align before syllabifying.}

\rev{The} \textbf{Spool} (\emph{supervised pooling}) \rev{strategy lies} between ZeroSyl and the MFA oracle.
It consists of a single linear map from frozen WavLM layer-13 features to a two-dimensional phasor.
The design draws inspiration from recent intracranial recordings that revealed rotational dynamics in the human auditory cortex, reported both for spoken words~\cite{zhang2025wordform} and for syllable-scale peak-rate landmarks in the speech envelope~\cite{stephen2023latent}.
\rev{A detailed walkthrough of the method is given in Appendix~\ref{app:spool}.}

The \rev{training} targets for Spool come from the MFA syllable alignments: each interval, pauses included, sweeps a phase of $0 \to 2\pi$, giving a per-frame target $(\cos\theta, \sin\theta)$.
Since the model is linear, we solve it in closed form with ordinary least squares on LibriSpeech train-clean-100~\cite{panayotov2015librispeech}.
At inference time, we take the cosine component of the predicted phasor (normalized to unit magnitude), smooth it with a three-frame moving average, and pick peaks with prominence 0.2 as boundaries; \rev{the remainder of the pipeline is unchanged}.
Spool is deliberately lightweight: MFA intervals guide the phasor targets, but the linear map reads frozen WavLM acoustics rather than the aligner's acoustic model, so predicted boundaries can still follow the encoder's true acoustic structure.
\rev{Since Spool is trained on the clean alignments of LibriSpeech, its performance is not influenced by alignment errors on Libri-Light.}

We also tested two simpler boundary predictors:
ordinary least squares predicting only the cosine of the phase (1D), and logistic regression predicting interval onsets.
Spool outperformed both on boundary F1 scores.

\rev{Fig.}~\ref{fig:systems-units} illustrates the resulting segmentations on a short excerpt: fixed-rate boundaries advance at constant intervals regardless of syllable structure, whereas the variable-rate systems adapt segment length to the speech.

\subsection{Quantization and silence handling}

Segment means are clustered with spherical $K$-means fit on LibriSpeech train-clean-100.
We use $K = 10\,000$ following~\cite{cho2025sylber,visser2026zerosyl}; for the fixed-rate systems\rev{,} we additionally \rev{test 15k and 20k clusters}, since fixed windows mix more content and might benefit from a larger codebook.

As in ZeroSyl, codebook entries that capture silence are collapsed into a single SIL unit\rev{, and consecutive SIL units are merged}.
For the syllable systems\rev{,} we cut the agglomerative dendrogram over the centroids into two branches and take the smaller branch as silence~\cite{visser2026zerosyl}.
This split is unreliable for the fixed-rate systems, whose windows mix speech and silence, so we instead collapse entries whose frames overlap aligned silence at least 90\% of the time.
Since the aligned silences come from MFA, this gives fixed poolers a slight supervised advantage compared to the truly unsupervised approaches (although a standard VAD system could fulfill this role in a fully unsupervised setup).

\subsection{Spoken language model}

For each system, we train an OPT-125M causal language model~\cite{zhang2022opt} on unit sequences from the 6k-hour split of Libri-Light~\cite{kahn2020librilight}.
We follow the ZeroSyl recipe.
Each model sees a context of 2048 tokens and uses an effective batch size of 81\,920 tokens per step.
Training starts with a linear warmup to $2\cdot10^{-4}$ over the first 8\% of steps, then switches to cosine annealing.
We train for 25k steps in total.
The fixed \rev{10~Hz} systems produce roughly twice as many tokens, so we train them for 50k steps to keep the amount of speech seen comparable.

\section{Experiments}

\subsection{Setup}

All intrinsic boundary and clustering metrics are computed on the 5.4-hour LibriSpeech dev-clean set~\cite{panayotov2015librispeech}, using the MFA syllable alignments as ground truth.
Similar to ZeroSyl, boundary metrics use a \rev{50~ms} tolerance and include precision, recall, F1, over-segmentation, and R-value~\cite{rasanen2009rvalue}.
In addition, we report token F1, which requires both edges of a segment to be correct.
For clustering, each predicted segment is mapped to the ground-truth syllable with the largest overlap, and we report cluster purity, inverse purity, and adjusted mutual information (AMI).
Bitrate is the empirical entropy rate of the collapsed unit sequences~\cite{dunbar2022lessons}.
We also report the token rate in Hz.

Downstream, we probe each language model with likelihood comparisons, where the model must assign a higher likelihood to the correct member of a pair.
sWUGGY pairs a real word with a matched non-word (e.g., \emph{think} vs. \emph{thunt})\rev{,} and sBLIMP pairs a grammatical sentence with an ungrammatical one (e.g., \emph{doctors exit those museums} vs. \emph{doctors exit those museum}).
Both come from the ZeroSpeech sLM21 benchmark~\cite{dunbar21zerospeech,nguyen2020zerobenchmark}.
Topic StoryCloze (tSC) tests narrative coherence: the model hears a four-sentence spoken story and must prefer its true continuation over a continuation from a different story~\cite{hassid2024twist}.
To account for training variance, we train each language model with three random seeds and report the mean and standard deviation over seeds.
For context, Table~\ref{tab:slm} also reports a text upper bound from~\cite{poli2025spidr}: the same OPT-125M model trained on Libri-Light transcriptions for the same amount of data.

\subsection{Results}

\begin{table}[t!]
\renewcommand{\arraystretch}{1.15}
\caption{Syllable boundary detection performance on LibriSpeech dev-clean (\%, \rev{50~ms} tolerance). P: precision, R: recall, OS: over-segmentation, R-val: R-value. Token F1 requires both segment edges to be correct.}
\label{tab:boundaries}
\centering
\footnotesize
\begin{tabularx}{\columnwidth}{@{}L *{6}{d{3.0}} @{}}
\toprule
Boundaries & \multicolumn{1}{c}{P} & \multicolumn{1}{c}{R} & \multicolumn{1}{c}{F1}
       & \multicolumn{1}{c}{OS} & \multicolumn{1}{c}{R-val} & \multicolumn{1}{c@{}}{Token-F1} \\
\midrule
ZeroSyl (unsup.) & 70 & 77 & 74 & 10 & 76 & 56 \\
Spool (sup.)      & 93 & 92 & 93 & -1 & 94 & 87 \\
MFA (oracle)            & 100 & 100 & 100 & 0 & 100 & 100 \\
\bottomrule
\end{tabularx}
\end{table}

\begin{table}[t!]
\renewcommand{\arraystretch}{1.15}
\caption{Syllable clustering quality, bitrate, and token rate on LibriSpeech dev-clean. $K$ is the codebook size before silence collapse. Purity, inverse purity (InvP), and adjusted mutual information (AMI) are percentages.}
\label{tab:clustering}
\centering
\footnotesize
\begin{tabularx}{\columnwidth}{@{}L c d{3.0} d{1.1} *{3}{d{2.0}} @{}}
\toprule
System & $K$ & \multicolumn{1}{c}{Bitrate} & \multicolumn{1}{c}{Freq}
       & \multicolumn{1}{c}{Purity} & \multicolumn{1}{c}{InvP}
       & \multicolumn{1}{c@{}}{AMI} \\
       & & \multicolumn{1}{c}{(bit/s)} & \multicolumn{1}{c}{(Hz)}
       & \multicolumn{1}{c}{} & \multicolumn{1}{c}{}
       & \multicolumn{1}{c@{}}{} \\
\midrule
ZeroSyl      & 10k & 53 & 4.4 & 81 & 34 & 60 \\
Spool        & 10k & 51 & 4.3 & 86 & 35 & 63 \\
MFA          & 10k & 52 & 4.5 & \bnum{2.0}{89} & \bnum{2.0}{37} & \bnuml{2.0}{65} \\
\bottomrule
\end{tabularx}
\end{table}

\begin{table}[b!]
\renewcommand{\arraystretch}{1.15}
\caption{Spoken language modeling accuracy (\%) on the sLM21 development sets (sWUGGY, sBLIMP) and Topic StoryCloze (tSC), reported as mean $\pm$ standard deviation over three seeds. $K$ is the codebook size before silence collapse. Bold marks the best variable-rate system per column.}
\label{tab:slm}
\centering
\footnotesize
\begin{tabularx}{\columnwidth}{@{}L c *{2}{c} >{\arraybackslash}c @{}}
\toprule
System & $K$ & sWUGGY & sBLIMP & tSC \\
\midrule
Fixed 5~Hz  & 10k & \msd{64.6}{0.8} & \msd{56.6}{0.8} & \msd{66.4}{0.5} \\
Fixed 5~Hz  & 15k & \msd{65.2}{0.7} & \msd{57.0}{0.7} & \msd{64.1}{1.1} \\
Fixed 5~Hz  & 20k & \msd{65.7}{0.8} & \msd{56.8}{0.8} & \msd{64.1}{1.7} \\
Fixed 10~Hz & 10k & \msd{74.2}{0.5} & \msd{58.0}{0.4} & \msd{69.1}{0.6} \\
Fixed 10~Hz & 15k & \msd{73.9}{0.6} & \msd{57.9}{0.2} & \msd{68.0}{1.2} \\
Fixed 10~Hz & 20k & \msd{74.0}{0.5} & \msd{58.5}{0.6} & \msd{69.5}{1.1} \\
\midrule
ZeroSyl      & 10k & \bmsd{66.6}{1.0} & \msd{58.9}{0.8} & \msd{67.0}{1.3} \\
Spool        & 10k & \msd{64.8}{0.7} & \msd{59.2}{1.0} & \msd{67.1}{2.0} \\
MFA          & 10k & \msd{63.9}{0.8} & \bmsd{61.5}{0.3} & \bmsd{69.5}{1.3} \\
\midrule
Text~\cite{poli2025spidr} & 4k & 79.3 & 67.7 & 83.3 \\
\bottomrule
\end{tabularx}
\end{table}

Table~\ref{tab:boundaries} confirms that supervision \rev{yields} much better syllable boundaries.
Spool lifts boundary F1 from ZeroSyl's 74\% to 93\% and token F1 from 56\% to 87\%: a single supervised linear projection recovers most of the gap to the oracle.
Clustering evaluation in Table~\ref{tab:clustering} follows the same order: MFA (89\% purity, 65\% AMI) edges out Spool (86\%, 63\%), both ahead of ZeroSyl (81\%, 60\%).
We omit fixed-rate strides from Tables~\ref{tab:boundaries} and~\ref{tab:clustering} because those metrics assume syllable-like segments, where fixed-rate systems are inherently worse than ZeroSyl.
Fixed windows are evaluated downstream instead.

If boundary quality were the bottleneck, the spoken language modeling scores in Table~\ref{tab:slm} would follow the same ranking. \rev{However, they do not.}
ZeroSyl, \rev{with} the worst boundaries of the three syllable-scale systems, achieves the best lexical scores: 66.6\% on sWUGGY, against 64.8\% for Spool and 63.9\% for MFA.
MFA scores highest on sBLIMP (61.5\% vs.\ ZeroSyl's 58.9\%) and tSC (69.5\% vs.\ 67.0\%).
On sBLIMP, MFA's 2.6-point gain over ZeroSyl closes roughly a third of the gap to the text upper bound (67.7\%), so better boundaries do appear to help syntax.
\rev{Even so,} MFA \rev{still} leaves spoken models more than six points below text: most of the spoken--text deficit remains.
In other words, once boundaries are roughly syllabic, matching them to forced-aligned syllables does not clearly improve the language model, and can even hurt lexically.

\rev{A potential confound of this frozen-encoder setup is that ZeroSyl boundaries follow WavLM's native acoustics, whereas MFA targets text-aligned cuts (and Spool lies somewhere in between).}
\rev{Yet every system mean-pools the same WavLM acoustics.}
\rev{When using MFA's boundaries (and to some extent Spool's), this could blend adjacent acoustics into blurred embeddings, hurting lexical scores.}
\rev{Alignment errors on noisier Libri-Light audio may also contribute, though Spool -- trained only on clean LibriSpeech -- shows the same lexical drop.}

\rev{These results suggest that} the syllable-scale systems sit near a ceiling set elsewhere in the pipeline -- the pooled segment representation, the quantizer, or the language model itself -- rather than by boundary placement.

\begin{figure}[b!]
\centering
\includegraphics[width=\columnwidth]{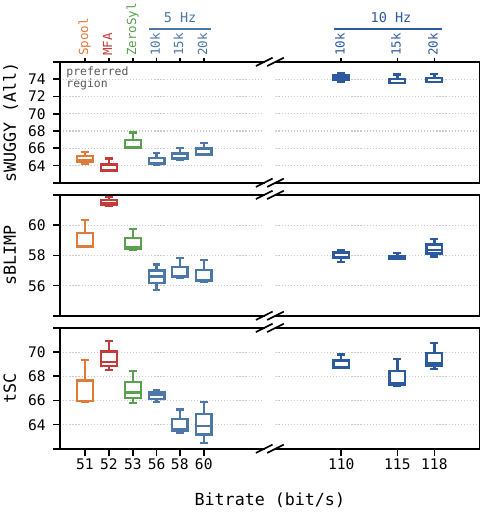}
\caption{Spoken language modeling accuracy (\%) versus bitrate on sWUGGY (all), sBLIMP, and tSC. Each box-and-whisker shows the spread over three seeds (whiskers span the full range). Fixed-rate systems are shown at codebook sizes of 10k, 15k, and 20k; ZeroSyl, Spool, and MFA use 10k. Variable-rate syllable systems sit in the preferred low-bitrate region; fixed \rev{10~Hz leads on sWUGGY and tSC, but} at much higher bitrates.}
\label{fig:slm-bitrate}
\end{figure}

\rev{Fig.}~\ref{fig:slm-bitrate} plots the same probes against bitrate.
Fixed \rev{5~Hz} is the bitrate-matched control: it operates at 56--\rev{60~bit/s} against ZeroSyl's \rev{53~bit/s, and is modestly} worse on every probe, e.g.\ 64.6--65.7\% on sWUGGY against ZeroSyl's 66.6\%, and 56.6--57.0\% on sBLIMP against 58.9\%.
Fixed \rev{10~Hz} does \rev{outperform} ZeroSyl on sWUGGY (up to 74.2\%) and on tSC, \rev{though at over double the bitrate, and} 
it still trails every syllable-scale system on sBLIMP.
Growing the fixed codebook from 10k to 20k \rev{clusters} barely moves these scores, so the gap is not a matter of codebook size.
The lexical strength of fixed \rev{10~Hz boundaries} echoes earlier findings that finer-grained units preserve the phonetic detail that lexical tasks reward~\cite{visser2026zerosyl,poli2025spidr}.
\rev{At a matched bitrate, however,} variable-rate syllable segmentation remains \rev{modestly} ahead.
Fixed pooling is only a substitute \rev{on sWUGGY and tSC} if one is willing to increase bitrate substantially.

\section{Conclusion}

\rev{We asked whether better syllable boundaries improve downstream spoken language modeling performance.}
\rev{Compared to oracle boundaries, downstream performance with unsupervised ZeroSyl boundaries already sits near a ceiling; future effort is better spent on the self-supervised representations, pooling, and clustering.}
\rev{Against fixed-rate pooling, variable-rate segmentation retains a modest edge at low bitrate (roughly 50~bit/s) and leads on syntax, whereas 10~Hz fixed pooling outperforms ZeroSyl on sWUGGY (74.2\% vs.\ 66.6\%) and competes on tSC when simplicity outweighs extra bitrate and compute.}

\rev{\textbf{Limitations:} Human syllable annotations would be a stronger reference than forced-aligned syllables, but remain infeasible at Libri-Light scale.}
\rev{In our frozen-encoder setup, imposing MFA and Spool boundaries on frozen WavLM features may blur mean-pooled embeddings, whereas ZeroSyl follows the encoder's native dynamics.}
\rev{Finally, our experiments cover only English, WavLM, and OPT-125M; testing generality requires repeating this comparison across phonologically diverse languages and alternative encoder and language model architectures.}

\appendices
\section{Spool Phasor Boundary Detection}
\label{app:spool}

\begin{figure}[h!]
\centering
\includegraphics[width=\columnwidth]{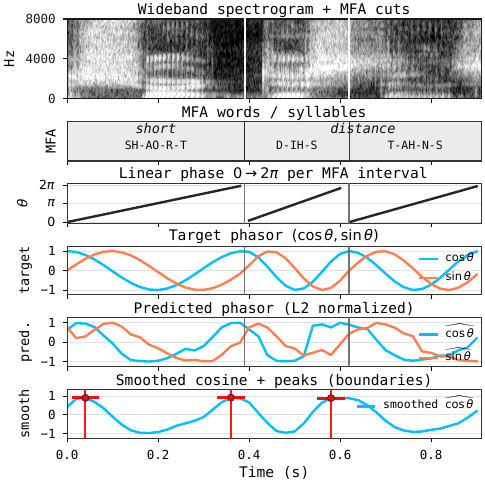}
\caption{Spool on the phrase \emph{short distance} (LibriSpeech sample). Top to bottom: wideband spectrogram with MFA boundaries (white); MFA word/syllable tier; linear phase $0\rightarrow 2\pi$ within each MFA interval; target $(\cos\theta,\sin\theta)$; predicted unit phasor; box-smoothed cosine with peaks (red) used as boundaries.}
\label{fig:spool-appendix}
\end{figure}

\rev{Fig.}~\ref{fig:spool-appendix} \rev{illustrates} the Spool method.
Each MFA syllable interval, pauses included, is assigned a linear phase that sweeps $0\rightarrow 2\pi$, giving per-frame targets $(\cos\theta,\sin\theta)$.
A single linear map from frozen WavLM layer-13 features predicts this phasor.
\rev{The predicted phasor is normalized to unit magnitude; its cosine component is} box-smoothed (3 frames), and peaks are detected (prominence $0.2$) to obtain segment boundaries.

\IEEEtriggeratref{12}
\bibliographystyle{IEEEtran}
\bibliography{refs}

\end{document}